\documentclass[letterpaper]{article} 
\usepackage{aaai2027} 
\usepackage[hyphens]{url} 
\usepackage{graphicx} 
\usepackage{natbib} 
\usepackage{caption} 
\usepackage[protrusion=false]{microtype}
\usepackage{amsmath,amssymb}
\usepackage{booktabs}
\usepackage{array}
\usepackage{multirow}
\usepackage{tabularx}
\usepackage{xspace}
\newcommand{\method}{\textsc{DyVerif}\xspace}
\newcommand{\best}[1]{\textbf{#1}}
\newcommand{\second}[1]{\underline{#1}}
\newcolumntype{Y}{>{\raggedright\arraybackslash}X}
\newcolumntype{C}{>{\centering\arraybackslash}X}

\title{Freeze the Claim, Adapt the Evidence Workflow:\\
Fine-Grained Fact Verification with Multi-Agent Systems}
\author{Chen Han\textsuperscript{\rm 1,2}, Shuangyue Qian\textsuperscript{\rm 3}, Yijia Ma\textsuperscript{\rm 1}, Bohan Yu\textsuperscript{\rm 2,4}, Jin Tan\textsuperscript{\rm 5}, Xijin Tang\textsuperscript{\rm 1,2}}
\affiliations{
\textsuperscript{\rm 1}State Key Laboratory of Mathematical Sciences, Academy of Mathematics and Systems Science, Chinese Academy of Sciences\\
\textsuperscript{\rm 2}School of Advanced Interdisciplinary Sciences, University of Chinese Academy of Sciences\\
\textsuperscript{\rm 3}School of Economics and Management, University of Chinese Academy of Sciences, Beijing 100190, China\\
\textsuperscript{\rm 4}The Key Laboratory of Cognition and Decision Intelligence for Complex Systems,\\
Institute of Automation, Chinese Academy of Sciences\\
\textsuperscript{\rm 5}School of Economics and Management, Tsinghua University\\
\{hanchen23, qianshuangyue23, mayijia25, yubohan23\}@mails.ucas.ac.cn, tj26@mails.tsinghua.edu.cn, xjtang@iss.ac.cn
}

\begin{document}
\maketitle

\begin{abstract}
Modern fact-verification systems increasingly use adaptive workflows that decompose claims and gather evidence through retrieval, tool use, and multi-agent reasoning. In doing so, they can change the proposition under review by dropping qualifiers such as time, quantity, attribution, or comparison scope. We call this failure \textbf{verification-target drift}. Existing methods improve decomposition or retrieval without explicitly preventing changes to the accepted target during execution. We introduce \method, a framework that separates target representation from evidence acquisition and assessment. Heterogeneous decomposers propose atomic representations, and constrained consensus selects scope-preserving targets for freezing. A guarded planner then selects evidence operators for retrieval, conflict resolution, and synthesis, while deterministic guards prevent target changes. We evaluate \method on Snopes, LIAR-Plus, and AVeriTeC. In a target-fidelity audit, mutable workflows change 9.6--14.8\% of accepted targets, while freezing prevents downstream mutation by construction. In end-to-end evaluation, \method{}-Strong outperforms all compared baselines on accuracy, macro-F1, and evidence-aware metrics. Ablations of target representation, aggregation, routing, and evidence operators reduce accuracy by up to 4.28 percentage points and Joint Verdict--Evidence (JVE) scores by up to 8.14 points. In matched comparisons across the three datasets, freezing improves accuracy by 1.6--3.2 points and evidence-aware scores by 2.0--4.4 points under both single and consensus decomposition. Fixing \textbf{what} is verified while adapting \textbf{how} it is verified improves target fidelity, verdict accuracy, and evidence grounding.
\end{abstract}

\section{Introduction}

Fact-checking systems often decompose complex claims into smaller units to facilitate retrieval and multi-step reasoning. Decomposition can also change the proposition under review. Consider a claim that earthquakes in T\"urkiye and Syria had killed more than 50,000 people by a specified date. A report issued after the cutoff may include deaths recorded later. A count for T\"urkiye alone covers only part of the region, and a description of substantial casualties leaves the numerical threshold open. A search that drops any of these constraints can return highly relevant passages about a different proposition. The system may then produce a well-supported verdict while the original question remains unresolved.

Target fidelity can fail during decomposition or during execution. Earlier methods generate tractable subclaims or reasoning programs~\cite{min2023factscore,pan2023programfc,chen2024wild}, and recent work adapts decomposition granularity to downstream verifiers~\cite{lu2025optimizing,zheng2025afev,magomere2026distill}. DnDScore further shows that adding context can improve verifiability while changing the content presented for verification~\cite{wanner2025dndscore}. We call an initial representation error an \emph{unfaithful decomposition} and reserve \emph{verification-target drift} for changes to the truth conditions of an already accepted target.

During adaptive execution, omitting a cutoff date or weakening a comparison changes the target and therefore constitutes drift. Treating dependent reports as independent corroboration is an evidence-processing error that leaves the proposition intact. Iterative retrieval, tool use, and multi-agent coordination help address missing or conflicting evidence~\cite{gao2023rarr,xie2025fire,shukla2025rav,lin2025factaudit,du2024debate}. Evaluating such workflows requires checking both target preservation and the handling of evidence.

\begin{figure*}[!t]
\centering
\includegraphics[width=\textwidth]{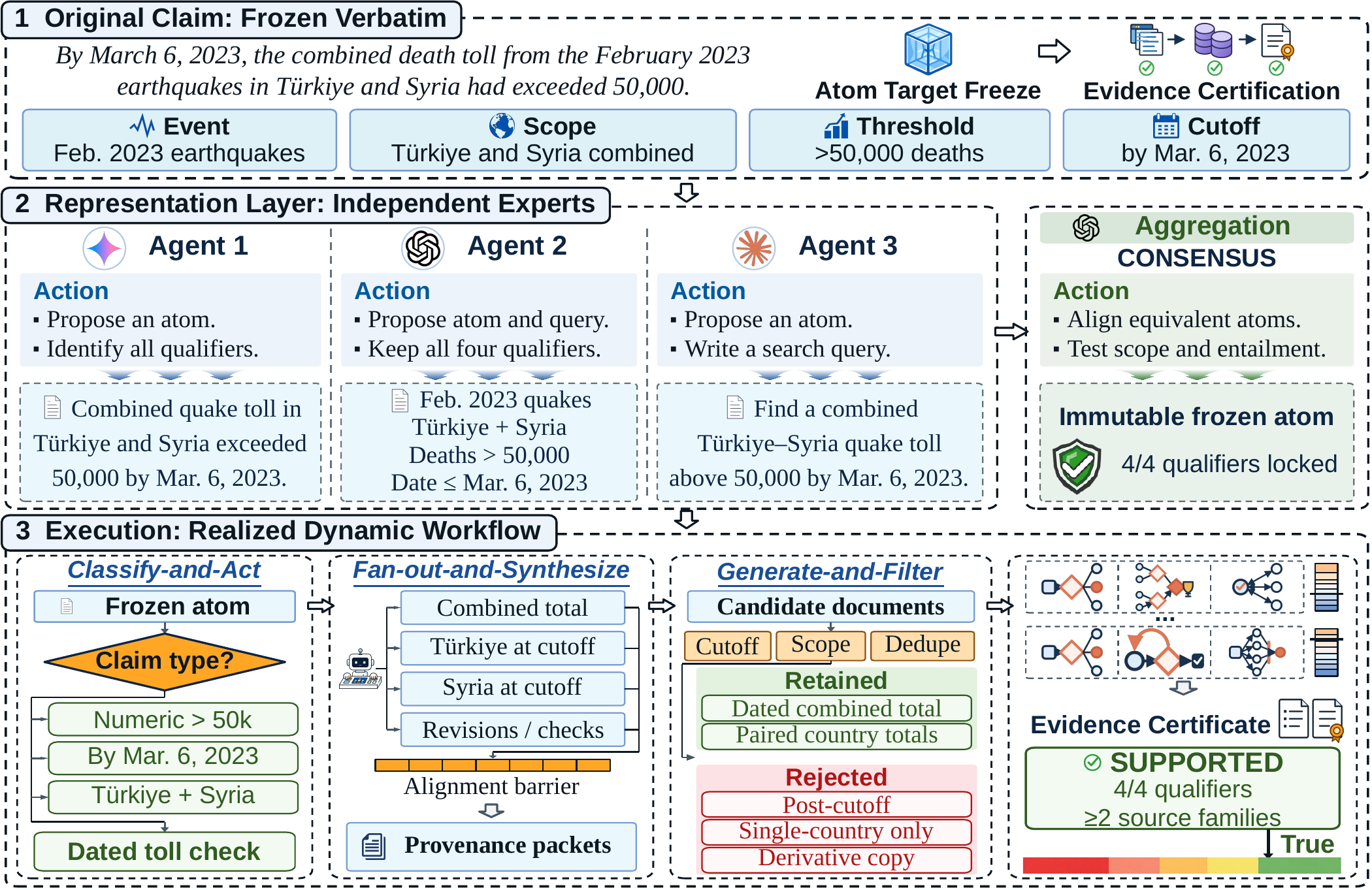}
\caption{End-to-end \method trace for an earthquake death-toll claim. Three independent experts propose complementary atomic representations that preserve the event, combined geographic scope, numerical threshold, and cutoff date. Constrained consensus aligns the proposals and freezes the accepted target. The execution layer uses this target to compose claim classification, parallel evidence acquisition, provenance synthesis, qualifier-aware filtering, and adversarial verification.}
\label{fig:workflow}
\end{figure*}

Can evidence acquisition remain adaptive while the verification target stays fixed? We separate target representation from execution. The representation layer specifies \emph{what} to verify, preserving attribution, time, location, quantity, negation, modality, and comparison scope. The execution layer determines \emph{how} to verify the target by adapting queries, tools, sources, evidence tests, conflict handling, and stopping decisions. It can update the evidence state while keeping the accepted target fixed. If aligned evidence is unavailable, the workflow records uncertainty and retains the original proposition.

Figure~\ref{fig:workflow} illustrates how \method implements this separation. Heterogeneous decomposers independently propose canonical atomic targets and search-oriented renderings. Constrained consensus aligns truth-conditionally equivalent proposals, checks claim coverage, assigns representation-confidence weights, and freezes each accepted atom. A guarded planner composes six evidence operators based on atom type and certificate state. Deterministic guards reject actions that would modify the atom, violate evidence policy, exceed the budget, or cause invalid state transitions. Once execution reaches a declared certificate state, the system computes a claim score and maps it to a label using thresholds fixed on training data.

A 300-claim audit measures representation errors during target construction and drift after target acceptance. Mutable workflows alter 9.6--14.8\% of accepted atoms. Freezing prevents downstream mutation by construction, and combining consensus with freezing yields 94.7\% end-to-end target fidelity. Across Snopes, LIAR-Plus, and AVeriTeC, \method{}-Strong outperforms the baselines on accuracy, macro-F1, and evidence-aware metrics. A matched $2\times2$ evaluation shows that freezing improves verdict and evidence performance under both single and consensus decomposition.

We make three contributions.
\begin{itemize}
\item We define verification-target drift and introduce an audit that distinguishes initial representation errors from changes after target acceptance.
\item We propose \method, which combines consensus-based target construction, immutable targets, guarded adaptive evidence acquisition, and auditable evidence certificates.
\item We quantify drift in mutable workflows, compare \method with fact-checking baselines on three datasets, and measure the gains from freezing under matched conditions.
\end{itemize}

\section{Related Work}

\paragraph{Claim decomposition and representation.}
Fact verification encompasses Wikipedia-based claims, political statements, and open-web settings that require temporally valid evidence~\cite{thorne2018fever,wang2017liar,alhindi2018evidence,schlichtkrull2023averitec,schlichtkrull2024averitec}. Decomposing complex claims into atomic units facilitates retrieval and reasoning~\cite{min2023factscore,pan2023programfc,chen2024wild}. Recent work optimizes decomposition granularity for downstream verification~\cite{lu2025optimizing,zheng2025afev,magomere2026distill}, while DnDScore shows how decomposition and contextualization can change the proposition itself~\cite{wanner2025dndscore}. \method allows search-oriented renderings to adapt while preserving the truth conditions of the canonical target.

\paragraph{Adaptive evidence acquisition.}
Adaptive verification interleaves retrieval, reasoning, and evidence revision~\cite{yao2023react,gao2023rarr,putta2025claimcheck,wang2025evicheck,xie2025fire}. Debate-to-Detect (D2D) frames misinformation detection as a debate~\cite{han2025debate}. ED2D adds retrieval and examines how debate transcripts influence readers' beliefs~\cite{han2026beyond}. Stateful systems coordinate sources or revisit evidence as results emerge~\cite{qian2026rvr,gong2026wkgfc}. \method adapts queries and evidence acquisition while preserving the accepted target.

\paragraph{Agent workflows and process-level evaluation.}
Agent roles and control flow shape reasoning~\cite{du2024debate,dibia2024autogen,xu2025evoagentx,yue2026workflow}, and topology affects conformity~\cite{han2027conformity}. Process benchmarks examine how agents reach answers~\cite{shao2026seekbench}. RuleWorld tests stepwise rule application~\cite{yu2026ruleworld}, and RuleWeaver measures rule precision and recall~\cite{yu2026ruleweaver}. \method tracks target fidelity, the evidence behind each verdict, and why execution stops.

\section{\method: Target-Stable Verification}

Given a claim $c$ and optional metadata $m$, the representation layer produces frozen atoms $A=\{a_i\}_{i=1}^{n}$ with weights $W=\{w_i\}_{i=1}^{n}$. For each atom, the execution layer produces an evidence set $E_i$, execution trace $T_i$, signed score $v_i$, and evidence certificate $\kappa_i$. The framework aggregates atom-level outputs into a claim score $s_c$ and derives the benchmark label $y_c$.

\subsection{Freezing the Verification Target}

Each atom is represented as
\begin{equation}
a_i=(s_i,\pi_i,o_i,t_i,\ell_i,q_i,u_i,z_i),
\end{equation}
where $s_i$, $\pi_i$, and $o_i$ denote the subject, relation, and object, respectively. The fields $t_i$ and $\ell_i$ specify temporal and spatial scope, and $q_i$ encodes quantities, polarity, modality, and comparison conditions. The field $u_i$ records attribution, and $z_i$ identifies the atom type. A valid atom expresses a single, self-contained proposition that is entailed by $c$ and preserves its scope. Together, the atoms in $A$ must cover every truth-conditional unit in the original claim. Missing context leaves an atom incomplete, and unsupported additions change its meaning.

The canonical atom specifies the proposition under review, and its search-oriented rendering serves only as a retrieval aid. The rendering may expand an acronym, substitute an unambiguous alias, or reformat a date, provided it preserves every field of $a_i$. The system checks each paraphrase against the canonical tuple before execution and falls back to the canonical wording if the paraphrase changes the tuple. Each of $M$ heterogeneous experts independently proposes an atom and a search rendering. The consensus stage clusters proposals only if they agree on entities, attribution, polarity, time, and quantity. A final judge removes redundant atoms and checks claim-level coverage. For each accepted cluster $G_i$, the representation weight is
\begin{equation}
w_i=\alpha+(1-\alpha)\frac{\sum_{m\in G_i}r_m}{\sum_{m=1}^{M}r_m},
\label{eq:consensus}
\end{equation}
where $r_m$ is expert $m$'s mean pass rate on atomicity, entailment, self-containment, scope preservation, and claim-level coverage in a decomposition audit on the training partition. We fix $\alpha=.15$ before end-to-end evaluation so that valid minority proposals retain nonzero weight. The weight $w_i$ measures confidence that the representation is faithful to the claim. Once the judge accepts $a_i$ and $w_i$, the runtime freezes both and records a content hash. Queries may paraphrase the atom for retrieval, but execution evaluates all evidence against the canonical fields.

The earthquake example illustrates why the distinction matters. A query can use a local spelling for a country or name each country separately to locate national reports. The accepted atom still refers to the combined toll by the specified date. To use the national figures together, the verifier must check that they cover the same time window and that the counts refer to disjoint populations. These checks follow from the fields of the accepted atom, regardless of which query retrieved each report.

\subsection{Adapting the Evidence Workflow}

For each frozen atom, the execution layer stores the immutable target, source policy, issued queries, retrieved passages, provenance, evidence judgments, unresolved conflicts, certificate fields, remaining budget, and action history. Before each planning step, deterministic guards exclude actions that would modify the atom, violate source policy, exceed the budget, or cause an invalid state transition. A model-based router ranks actions by their contribution to certificate completion, coverage of missing qualifiers, evidence novelty, and resolution of conflicts, in that order. When actions tie, it selects the one requiring fewer calls. The runtime commits an action only after verifying its schema, scope, provenance, and budget compliance. Invalid outputs trigger bounded retries or deterministic fallback.

\begin{figure}[t]
\centering
\includegraphics[width=\columnwidth]{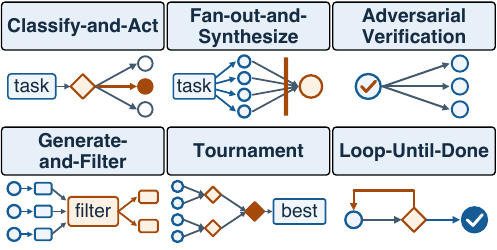}
\caption{Six operators for adaptive evidence acquisition. The guarded planner selects and combines operators based on the atom type, evidence state, and unresolved conflicts while preserving the frozen target.}
\label{fig:operators}
\end{figure}

We adapt six Claude Code workflow patterns~\cite{anthropic2026dynamicworkflows,anthropic2026harness} as evidence acquisition operators. As Figure~\ref{fig:operators} shows, the planner selects and combines them on demand based on the atom type and certificate state.

\begin{itemize}
\item \textbf{Classify-and-Act} selects an evidence acquisition strategy based on atom type.
\item \textbf{Fan-out-and-Synthesize} retrieves from independent source families and merges aligned evidence.
\item \textbf{Generate-and-Filter} diversifies queries and filters out redundant or misaligned evidence.
\item \textbf{Adversarial Verification} searches for counterevidence and checks for qualifier or scope mismatches.
\item \textbf{Tournament} compares competing evidence packets and retains the most credible ones.
\item \textbf{Loop-Until-Done} revisits unresolved objectives until certification, evidence saturation, source exhaustion, or budget exhaustion.
\end{itemize}

A workflow can skip, combine, or repeat operators as evidence accumulates. For example, several search results may reproduce the same wire report. After deduplication, the planner can direct a new search toward an independent source family. If two reports disagree, it can first check their time windows and denominators and then compare the aligned evidence.

The runtime counts each parallel call against the budget. It waits for all branches of the selected operator to finish before validating and deduplicating their outputs. It then merges the outputs into the permitted state fields and saves a checkpoint. Recovery resumes from the latest validated checkpoint with the same frozen atom. Execution stops when it produces an informative certificate, further retrieval adds no source family or qualifier coverage, admissible sources are exhausted, or the budget expires.

\subsection{Certifying Evidence and Scoring Claims}

Each evidence record stores its source family, publication time, originating query, cited span, stance $\sigma_e\in[-1,1]$, confidence $p_e$, and qualifier-alignment scores. Pages from the same publisher or upstream report belong to one source family and count as a single source for corroboration. An informative certificate is \emph{stance-resolved} when qualifying records from at least two independent source families agree on the stance and all other qualifying records agree with them. It is \emph{conflict-bearing} when credible, aligned evidence on both sides cannot be reconciled without discarding qualified evidence. If the workflow ends without an informative certificate because evidence is insufficient or misaligned, or because admissible sources or budget run out, it marks the atom \textsc{Unverifiable}.

Evidence admission depends on the least-aligned required qualifier. For every atom, the verifier checks the subject, relation, and object, together with all applicable temporal, geographic, numerical, attributional, and comparative constraints. It also checks polarity and modality when these affect the claim. Fully aligned records enter the evidence set. The trace retains rejected candidates and the fields on which they failed, allowing the planner to target gaps in subsequent searches. For each admitted record, $\omega_e$ averages source authority, primary-source directness, temporal validity, and minimum qualifier alignment. Within each source family, the verifier retains the record with the highest product of evidence weight and judgment confidence. Thus, a report and its syndicated copies contribute a single term to the score. With numerical stabilizer $\delta>0$, the signed atom score is
\begin{equation}
v_i=\frac{\sum_{e\in E_i}\omega_e p_e \sigma_e}
{\sum_{e\in E_i}\omega_e p_e+\delta}.
\end{equation}

Let $g_i=1$ for atoms with stance-resolved or conflict-bearing certificates and $g_i=0$ otherwise. Evidential confidence $\gamma_i$ is the smaller of the normalized evidence mass and the minimum required-field coverage. For conflict-bearing certificates, $\gamma_i$ is further bounded by the smaller of the supporting and refuting evidence masses. With an unresolved penalty $\beta=.5$ fixed before evaluation, we compute
\begin{equation}
z_c=\frac{\sum_i w_i[g_i\gamma_i v_i-(1-g_i)\beta\gamma_i]}
{\sum_i w_i+\delta},
\quad s_c=50(1+z_c).
\label{eq:score}
\end{equation}

When one side has little evidence, this bound on $\gamma_i$ limits the influence of the stronger side. We select score-to-label mappings on training data and hold them fixed across matched variants. For Snopes and LIAR-Plus, monotone score intervals map $s_c$ to the label. For AVeriTeC, the ordered projection first assigns \textsc{Not Enough Evidence} if any required atom has insufficient evidence. Otherwise, any conflict-bearing certificate yields \textsc{Conflict/Cherrypicking}. The remaining claims are assigned \textsc{Supported} or \textsc{Refuted} by thresholding. Supplementary Table~S2 lists the intervals and projection rules.

\begin{table*}[!t]
\centering
\setlength{\tabcolsep}{3pt}
\begin{tabularx}{\textwidth}{@{}>{\raggedright\arraybackslash}p{.15\textwidth}>{\raggedright\arraybackslash}p{.155\textwidth}CCCC@{}}
\toprule
\multicolumn{2}{c}{\textbf{Configuration}}
& \multicolumn{2}{c}{\textbf{Representation fidelity}}
& \multicolumn{2}{c}{\textbf{Execution fidelity}} \\
\cmidrule(lr){1-2}
\cmidrule(lr){3-4}
\cmidrule(lr){5-6}
\textbf{Decomposition}
& \textbf{Target policy}
& \mbox{\textbf{Qualifier recall}~$\uparrow$}
& \mbox{\textbf{Claim coverage}~$\uparrow$}
& \mbox{\textbf{Drift}~$\downarrow$}
& \mbox{\small\textbf{End-to-end fidelity}~$\uparrow$} \\
\midrule
Single & Mutable & 82.6 & 86.9 & 14.8 & 76.3 \\
Consensus & Mutable & 94.0 & 96.2 & 9.6 & 89.8 \\
\addlinespace[1.5pt]
Single & Frozen & 82.6 & 86.9 & 0.0 & 81.5 \\
\textbf{Consensus}
& \textbf{Frozen (\method)}
& \best{94.0}
& \best{96.2}
& \best{0.0}
& \best{94.7} \\
\bottomrule
\end{tabularx}
\caption{Target fidelity (\%). Representation metrics compare accepted atoms with the original claim. Execution drift captures differences between the accepted atom and the proposition reconstructed from the terminal trace. End-to-end fidelity compares the reconstructed proposition with the original claim.}
\label{tab:fidelity}
\end{table*}

\section{Experiments}

We address four research questions. \textbf{RQ1 (Target fidelity):} How faithfully do target construction and execution preserve the original claim's truth conditions? \textbf{RQ2 (Dynamic workflow):} Does adaptive orchestration outperform a fixed workflow under matched representations, models, evidence components, and budgets? \textbf{RQ3 (Component contributions):} How do consensus decomposition, representation weighting, continuous scoring, adaptive routing, and individual evidence operators affect performance? \textbf{RQ4 (Effect of freezing):} How does freezing the accepted target affect verdict accuracy and evidence quality under matched execution settings?

\paragraph{Datasets and evidence access.}
We collect 10,044 claims from Snopes and evaluate them alongside two public benchmarks, LIAR-Plus (12,836 claims)~\cite{alhindi2018evidence} and AVeriTeC (4,568 claims)~\cite{schlichtkrull2024averitec}. The three datasets use five, six, and four verdict labels, respectively. Supplementary Table~S2 gives their fixed score-to-label mappings. For all primary comparisons, we fix the accessible evidence before prediction, independently of the gold verdict. For Snopes, we restrict retrieval by publication-time cutoffs. LIAR-Plus uses a frozen web snapshot that excludes verdict pages, and AVeriTeC uses the corrected, temporally filtered evidence store.

\paragraph{Baselines.}
The six reproduced baselines are Direct LLM, RAG-5, ReAct~\cite{yao2023react}, ProgramFC~\cite{pan2023programfc}, three-agent Multi-Agent Debate~\cite{du2024debate}, and EVICheck~\cite{wang2025evicheck}. All model-based roles in these baselines use GPT-5 at temperature zero. The systems share a retrieval interface, cache, label normalization procedure, and evidence output format wherever applicable. Direct LLM predicts a label from the claim and metadata alone, which accounts for the dashes in its evidence columns. RAG-5 conditions its prediction on the top five retrieved passages. ReAct interleaves search and reasoning, and ProgramFC executes a sequence of reasoning steps. The debate baseline uses three proposals and two rounds of discussion. EVICheck judges individual pieces of evidence before aggregating them into a verdict. We also evaluate a Fixed Agent DAG that shares the settings of \method{}-Strong and changes only the workflow topology. Each atom follows a single classify--retrieve--filter--verify pass with no evidence-conditioned branches or returns to retrieval.

\paragraph{Model configurations.}
We test three model tiers and hold all non-model settings fixed. Strong uses GPT-5, Gemini-3-Pro, and Claude-Opus-4.5 as decomposers. Mid uses GPT-4.1, Gemini-2.5-Pro, and Claude-Sonnet-4.5, and Small uses GPT-4o, Gemini-2.5-Flash, and Claude-Haiku-4.5. GPT-5 serves as the consensus judge at all three tiers, and all models run at temperature zero. Per atom, the budget allows up to six execution rounds, 32 agent calls, 16 search calls, and 24 retained evidence items. An informative certificate requires qualifying evidence from at least two independent source families.

\paragraph{Metrics.}
We report accuracy and macro-F1 on all three datasets. Accuracy measures overall verdict correctness, while macro-F1 weights labels equally, reducing the influence of frequent classes. We also report the official AVeriTeC Score (AVS), which jointly evaluates verdict correctness and question--answer evidence quality. For Snopes and LIAR-Plus, which lack an equivalent official metric, we use Joint Verdict--Evidence (JVE):
\begin{equation}
\mathrm{JVE}_{D}=\frac{100}{|D|}\sum_{c\in D}
\begin{aligned}[t]
&\mathbf{1}[\nu(\hat y_c)=\nu(y_c)]\\[-2pt]
&{}\cdot\mathbf{1}[\mathrm{HM}(\hat E_c,E_c^*)>0.25],
\end{aligned}
\label{eq:jve}
\end{equation}
where $\nu$ maps dataset labels to the support, refute, mixed, and unverifiable families. The function $\mathrm{HM}$ is the maximum one-to-one Hungarian token-matching score between predicted and reference evidence, normalized by the size of the larger set. A claim receives credit only if its normalized verdict agrees with the reference and its evidence alignment exceeds the fixed threshold.

The one-to-one assignment matters when multiple retrieved passages overlap the same reference. Each reference can contribute to a single match, and unmatched passages increase the denominator when the predicted set is larger. Conversely, a short prediction that covers only part of a longer reference set is normalized by the full reference size. The resulting score reflects both coverage and redundancy.

\begin{table*}[!t]
\centering
\setlength{\tabcolsep}{3.1pt}
\begin{tabularx}{\textwidth}{@{}>{\raggedright\arraybackslash}p{.18\textwidth}*{9}{C}@{}}
\toprule
& \multicolumn{3}{c}{\textbf{Snopes}}
& \multicolumn{3}{c}{\textbf{LIAR-Plus}}
& \multicolumn{3}{c}{\textbf{AVeriTeC}} \\
\cmidrule(lr){2-4}
\cmidrule(lr){5-7}
\cmidrule(lr){8-10}
\textbf{Method}
& \textbf{ACC}
& \textbf{F1}
& \textbf{JVE}
& \textbf{ACC}
& \textbf{F1}
& \textbf{JVE}
& \textbf{ACC}
& \textbf{F1}
& \textbf{AVS} \\
\midrule
Direct LLM
& 22.84 & 16.41 & --
& 24.73 & 20.92 & --
& 36.87 & 26.84 & -- \\

RAG-5
& 30.12 & 25.86 & 22.74
& 29.34 & 26.18 & 21.73
& 46.83 & 38.72 & 36.41 \\

Multi-Agent Debate
& 34.08 & 30.42 & 27.11
& 32.41 & 29.56 & 24.68
& 50.61 & 43.94 & 42.37 \\

ReAct
& 36.91 & 31.37 & 31.84
& 35.88 & 31.27 & 27.94
& 54.72 & 47.61 & 50.18 \\

ProgramFC
& 38.26 & 34.62 & 29.56
& 34.92 & 32.64 & 26.31
& 57.26 & 49.83 & 48.74 \\

EVICheck
& 37.74 & 35.08 & 34.21
& 36.31 & 31.96 & 30.42
& 56.41 & 51.26 & 55.12 \\

Fixed Agent DAG
& 41.02 & \second{39.56} & 37.12
& \second{39.11} & 35.28 & 32.41
& 61.84 & 56.78 & \second{60.08} \\

\method{}-Small
& 40.18 & 38.47 & \second{40.63}
& 38.27 & \second{36.17} & 31.24
& 60.56 & \second{58.31} & 58.76 \\

\method{}-Mid
& \second{43.06} & 39.14 & 40.28
& 38.82 & 35.81 & \second{34.26}
& \second{67.18} & 57.96 & 59.83 \\

\textbf{\method{}-Strong}
& \best{45.21} & \best{41.36} & \best{43.02}
& \best{41.12} & \best{38.04} & \best{36.31}
& \best{68.41} & \best{59.34} & \best{60.57} \\
\bottomrule
\end{tabularx}
\caption{End-to-end performance on Snopes, LIAR-Plus, and AVeriTeC. We report accuracy and macro-F1 for all three datasets, JVE for Snopes and LIAR-Plus, and the official AVeriTeC Score (AVS) for AVeriTeC. Bold and underlining mark the best and second-best results, respectively.}
\label{tab:main}
\end{table*}

\section{Results}

\subsection{RQ1: Is the Verification Target Preserved?}

\paragraph{Audit protocol.}
We audit a stratified sample of 300 claims from the three datasets, crossing single-expert and consensus decomposition with mutable and frozen execution. Two annotators independently compare each original claim with its accepted atoms and with the target reconstructed from the terminal trace. A third annotator adjudicates disagreements. We assess representation fidelity by measuring preservation of truth-conditional qualifiers (qualifier recall) and inclusion of all original propositions (claim coverage). We assess execution drift by identifying post-acceptance deletion, weakening, strengthening, substitution, or unsupported addition. End-to-end fidelity measures whether the terminal target preserves the original claim's truth conditions.

In Table~\ref{tab:fidelity}, consensus decomposition raises qualifier recall from 82.6\% to 94.0\% and claim coverage from 86.9\% to 96.2\%, regardless of whether execution uses mutable or frozen targets. Freezing preserves the accepted atom as represented, so any information lost during decomposition remains absent.

Qualifier recall and claim coverage measure distinct properties. A decomposition can preserve every qualifier in its returned atoms while omitting an entire proposition, or represent every proposition while weakening a qualifier. End-to-end target fidelity therefore requires complete coverage, faithful qualifier representation, and stability during execution.

Under mutable execution, 14.8\% of atoms drift with single decomposition and 9.6\% with consensus decomposition. End-to-end fidelity is correspondingly 5.2 and 4.9 percentage points lower than in the matched frozen variants. Read-only fields prevent post-acceptance mutation by construction. With consensus decomposition and a frozen target, end-to-end fidelity reaches 94.7\%. Consensus improves the initial representation, and freezing preserves it during execution.

\subsection{RQ2: Does Dynamic Orchestration Improve Verification?}

Table~\ref{tab:main} reports end-to-end results across the three datasets. Relative to Fixed Agent DAG, \method{}-Strong improves accuracy, macro-F1, and JVE by 4.19, 1.80, and 5.90 percentage points on Snopes and by 2.01, 2.76, and 3.90 points on LIAR-Plus. On AVeriTeC, the gains in accuracy, macro-F1, and AVS are 6.57, 2.56, and 0.49 points, respectively.

On Snopes and LIAR-Plus, the larger gains in JVE than in accuracy suggest that adaptive execution improves evidence grounding as well as verdict prediction. On AVeriTeC, \method{}-Strong leads all compared methods on accuracy, macro-F1, and AVS, the official joint evaluation metric. Strong leads on all nine reported metrics, although performance does not increase monotonically across the three model tiers on every metric. The Strong-tier comparison with Fixed Agent DAG isolates the effect of adaptive orchestration under matched models, representations, evidence components, and budget caps.

\begin{figure}[t]
\centering
\includegraphics[width=\columnwidth]{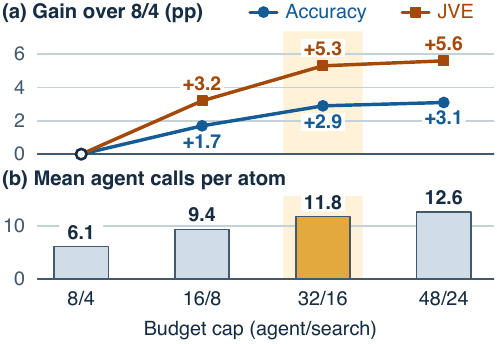}
\caption{Effect of execution budgets on Snopes. $A/S$ specifies per-atom caps of $A$ agent calls and $S$ search calls. Panel (a) reports gains relative to $8/4$, and panel (b) shows the mean number of agent calls made. Performance gains diminish beyond $32/16$ as mean calls continue to increase.}
\label{fig:behavior-budget}
\end{figure}

Figure~\ref{fig:behavior-budget} shows how the execution budget affects Snopes performance. A budget of $A/S$ allows up to $A$ agent calls and $S$ search calls per atom. Raising the budget from $8/4$ to $32/16$ improves accuracy by 2.9 points and JVE by 5.3 points. At $48/24$, total gains reach 3.1 and 5.6 points, respectively. This adds 0.2 points in accuracy and 0.3 points in JVE while mean realized agent calls rise from 11.8 to 12.6. The matched DAG comparison supports the contribution of evidence-conditioned orchestration, and the budget sweep shows diminishing returns beyond $32/16$.

\begin{table}[!t]
\centering
\begin{tabularx}{\columnwidth}{@{}>{\hsize=1.6\hsize\raggedright\arraybackslash}X>{\hsize=.7\hsize\centering\arraybackslash}X>{\hsize=.7\hsize\centering\arraybackslash}X@{}}
\toprule
\textbf{Variant} & \textbf{$\Delta$ ACC} & \textbf{$\Delta$ JVE} \\
\midrule
\multicolumn{3}{@{}l}{\itshape Representation and scoring} \\
Single decomposer & $-4.15$ & $-7.24$ \\
Uniform atom weights & $-2.63$ & $-4.37$ \\
Categorical aggregation & $-4.28$ & $-6.05$ \\
\midrule
\multicolumn{3}{@{}l}{\itshape Routing and topology} \\
Rule-only planner & $-2.41$ & $-5.12$ \\
Fixed Agent DAG & $-4.19$ & $-5.90$ \\
\midrule
\multicolumn{3}{@{}l}{\itshape Evidence operators} \\
w/o Fan-out-and-Synthesize & $-3.26$ & $-7.48$ \\
w/o Generate-and-Filter & $-2.34$ & $-5.67$ \\
w/o Adversarial Verification & $-3.18$ & $-6.12$ \\
w/o Tournament & $-1.42$ & $-7.06$ \\
w/o Loop-Until-Done & $-3.51$ & $-8.14$ \\
w/o Classify-and-Act & $-2.19$ & $-4.58$ \\
\bottomrule
\end{tabularx}
\caption{Snopes ablations. Values are percentage-point changes relative to \method{}-Strong. All variants reduce both metrics. Categorical aggregation yields the largest accuracy drop, and removing Loop-Until-Done yields the largest JVE drop.}
\label{tab:ablation}
\end{table}

\subsection{RQ3: Which Design Choices Matter?}

Table~\ref{tab:ablation} reports ablations on Snopes. Replacing consensus decomposition with a single decomposer reduces accuracy by 4.15 percentage points and JVE by 7.24 points. Categorical aggregation reduces the metrics by 4.28 and 6.05 points, respectively, and uniform atom weights also lower both metrics. Replacing adaptive orchestration with the matched Fixed Agent DAG reduces accuracy by 4.19 points and JVE by 5.90 points. The rule-only planner also underperforms the full system. The two comparisons show that adaptive routing improves on both a fixed topology and a hand-specified decision policy.

Removing any evidence operator lowers accuracy and JVE. Removing Loop-Until-Done produces the largest JVE reduction (8.14 points), followed by removing Fan-out-and-Synthesize (7.48 points) and Tournament (7.06 points). Across all ablations, categorical aggregation produces the largest accuracy loss, while removing Loop-Until-Done produces the largest JVE loss. Tournament illustrates how the two metrics can diverge. Its removal has the smallest effect on accuracy among the operator ablations and one of the largest effects on JVE. Choosing among competing evidence packets can therefore affect which supporting passages reach the output even when the predicted verdict stays the same.

\subsection{RQ4: Does Freezing Improve Verdict and Evidence Performance?}

\paragraph{Matched design.}
The matched $2\times2$ design crosses single and consensus decomposition with mutable and frozen targets. The single condition uses GPT-5 alone, and the consensus condition uses all three Strong-tier decomposers. In all four conditions, we hold the Strong-tier execution workflow, evidence setting, scoring rule, label projection, and budget caps fixed. Within each decomposition setting, the freezing effect is $\Delta_{\mathrm{freeze}}=\mathrm{Frozen}-\mathrm{Mutable}$.

Freezing improves both reported metrics on all three datasets (Table~\ref{tab:rq4}). Under single decomposition, accuracy improves by 2.5--3.2 points and evidence-aware scores by 3.0--4.4 points. Under consensus decomposition, where mutable targets drift less often (Table~\ref{tab:fidelity}), the gains are 1.6--2.1 points in accuracy and 2.0--2.9 points in JVE or AVS. On Snopes and LIAR-Plus, the larger JVE gains suggest that target stability helps recover evidence that aligns with the claim in addition to improving verdict selection.

Comparisons across decomposition conditions reflect both decomposition quality and target policy. Holding decomposition fixed shows that \emph{Frozen} outperforms \emph{Mutable} for every dataset--metric pair and that the gains are larger under \emph{Single} than under \emph{Consensus}.

\subsection{What Does the Trace Reveal Beyond the Verdict?}

Figure~\ref{fig:workflow} traces the verification of the earthquake death-toll claim. Given the same input, three models independently propose a canonical atom, structured qualifiers, and a search rendering. The models run in parallel and use the same decomposition task. The consensus stage checks atomicity, entailment, claim coverage, redundancy, and qualifier preservation before freezing the event, combined geographic scope, threshold, and cutoff date. The planner seeks a dated report of the combined toll, aligned country-level counts, and possible later revisions. Filtering retains evidence consistent with the cutoff and excludes post-cutoff updates, single-country totals offered as sufficient evidence, and derivative copies of upstream reports. Adversarial Verification checks time and geographic scope, possible double counting, the 50,000 threshold, and counterevidence. The admitted evidence supports the frozen atom at the March 6, 2023 cutoff, yielding a stance-resolved certificate with complete qualifier coverage.

\begin{table}[!t]
\centering
\setlength{\tabcolsep}{2.0pt}
\begin{tabular*}{\columnwidth}{@{\extracolsep{\fill}}cclrrr@{}}
\toprule
\textbf{Dataset} & \textbf{Metric} & \textbf{Decomp.}
& \textbf{Mutable} & \textbf{Frozen} & $\boldsymbol{\Delta}_{\textbf{freeze}}$ \\
\midrule
\multirow[c]{4}{*}{Snopes} & \multirow[c]{2}{*}{ACC} & Single & 38.1 & 41.1 & $+3.0$ \\
& & Consensus & 43.3 & 45.2 & $+1.9$ \\
& \multirow[c]{2}{*}{JVE} & Single & 31.4 & 35.8 & $+4.4$ \\
& & Consensus & 40.1 & 43.0 & $+2.9$ \\
\midrule
\multirow[c]{4}{*}{LIAR-Plus} & \multirow[c]{2}{*}{ACC} & Single & 34.9 & 37.4 & $+2.5$ \\
& & Consensus & 39.5 & 41.1 & $+1.6$ \\
& \multirow[c]{2}{*}{JVE} & Single & 26.6 & 30.4 & $+3.8$ \\
& & Consensus & 33.9 & 36.3 & $+2.4$ \\
\midrule
\multirow[c]{4}{*}{AVeriTeC} & \multirow[c]{2}{*}{ACC} & Single & 60.6 & 63.8 & $+3.2$ \\
& & Consensus & 66.3 & 68.4 & $+2.1$ \\
& \multirow[c]{2}{*}{AVS} & Single & 51.6 & 54.6 & $+3.0$ \\
& & Consensus & 58.6 & 60.6 & $+2.0$ \\
\bottomrule
\end{tabular*}
\caption{Matched comparison of mutable and frozen targets under single and consensus decomposition. Scores are percentages, and $\Delta_{\mathrm{freeze}}=\mathrm{Frozen}-\mathrm{Mutable}$ is the within-decomposition difference in percentage points. Snopes and LIAR-Plus use JVE, and AVeriTeC uses AVS.}
\label{tab:rq4}
\end{table}

Across traces, three recurring failure modes leave distinct records. A proposed query that drops the cutoff date changes the target's temporal scope. The guard rejects the rewrite, and the trace identifies the qualifier at risk. Several pages that reproduce one wire report create an appearance of corroboration. Their provenance links reveal the common source and explain why the planner continues searching. Finally, apparently conflicting counts may cover different dates or populations. Checking those fields can resolve the discrepancy before the verifier assigns a certificate. A conflict-bearing certificate requires opposing evidence that remains credible after alignment to the same proposition.

\section{Conclusion}

\method separates the construction of a verification target from the search for evidence. Heterogeneous decomposers propose atomic targets, constrained consensus fixes their scope, and a guarded planner adapts the search to each atom. The fidelity audit shows how these stages complement each other. Consensus improves coverage of the original claim, and freezing preserves the accepted representation throughout execution. Across three datasets, the full system achieves the highest accuracy, macro-F1, and evidence-aware scores among the methods compared. Freezing improves verdict accuracy and evidence-aware scores under both single and consensus decomposition.

\section*{Acknowledgments}
Supported by the National Social Science Fund of China (No.~23~\&~ZD331).

\bibliography{references}

\clearpage
\raggedbottom
\setcounter{table}{0}
\setcounter{figure}{0}
\setcounter{equation}{0}
\renewcommand{\thetable}{S\arabic{table}}
\renewcommand{\thefigure}{S\arabic{figure}}
\renewcommand{\theequation}{S\arabic{equation}}
\twocolumn[{\centering\Large\bfseries Supplementary Material\par\medskip}]
\section{Matched Baseline Contracts}

Table~\ref{tab:baseline_recipes} summarizes the implementation contracts used in the end-to-end comparison. The six reproduced external baselines use GPT-5 for every model-based role at temperature zero. They share the retriever interface, label-normalization utilities, evidence-output schema, and cache with \method{}, as well as applicable search and agent-call caps. Fixed Agent DAG instead uses the complete Strong-tier assignment and is the only baseline fully matched to \method{}-Strong in models, components, and maximum budgets.

\begin{table*}[t]
\centering
\scriptsize
\setlength{\tabcolsep}{4pt}
\renewcommand{\arraystretch}{1.1}
\begin{tabularx}{\textwidth}{@{}p{.16\textwidth}YYYY@{}}
\toprule
\textbf{Method} & \textbf{Model(s) and inputs} & \textbf{Retrieval/actions} & \textbf{Stopping} & \textbf{Output}\\
\midrule
Direct LLM & GPT-5; claim and metadata & None & One pass & Label only; evidence score: -\\
RAG-5 & GPT-5; claim, metadata, and top retrieved passages & Five retrieved passages & One evidence-conditioned pass & Label plus retained passages\\
ReAct & GPT-5 controller; claim, metadata, and shared search API & Interleaved search and reasoning & Budget, answer, or no-new-evidence stop & Label and cited snippets\\
ProgramFC & GPT-5 program generator and executor; claim and metadata & Decomposition into executable reasoning steps using shared tools & Program completion or budget & Label, program trace, and evidence spans\\
Multi-Agent Debate & Three GPT-5 agents and a GPT-5 verdict role; claim, metadata, and shared evidence pool & Three proposals and two discussion rounds & Fixed rounds & Label, debate summary, and evidence packets\\
EVICheck & GPT-5 evidence judge and verdict aggregator; claim, metadata, and shared evidence pool & Per-evidence judgment and combined verification & Evidence set exhausted or budget & Label and per-evidence judgments\\
Fixed Agent DAG & Exact Strong-tier assignment; frozen atoms from \method{} & Fixed classify--retrieve--filter--verify pass & One pass per atom & Continuous score, label, and traces\\
\method{} & Tier-specific Small, Mid, or Strong assignment; atoms frozen by constrained consensus & Dynamic operator selection per atom & Certificate, novelty saturation, source exhaustion, or budget & Continuous score, label, evidence certificates, and traces\\
\bottomrule
\end{tabularx}
\caption{Implementation contracts for the end-to-end comparison. The six external baselines use GPT-5 for all model-based roles. Fixed Agent DAG uses the exact Strong-tier assignment and is the only baseline fully model- and cap-matched to \method{}-Strong.}
\label{tab:baseline_recipes}
\end{table*}

We define three decomposer capability tiers while leaving prompts, interfaces, guards, aggregation, label projection, and budget caps unchanged. Strong uses GPT-5, Gemini-3-Pro, and Claude-Opus-4.5; Mid uses GPT-4.1, Gemini-2.5-Pro, and Claude-Sonnet-4.5; and Small uses GPT-4o, Gemini-2.5-Flash, and Claude-Haiku-4.5. GPT-5 serves as the consensus judge in all three tiers. Fixed Agent DAG uses the Strong-tier assignment exactly. Thus, only \method{}-Strong versus Fixed Agent DAG is model- and cap-matched; Mid and Small measure sensitivity to decomposer capability rather than tier-specific gains from dynamic routing.

\section{Matched RQ4 Evaluation Protocol}

The RQ4 comparison crosses single versus consensus decomposition with mutable versus frozen target policies while holding the Strong-tier execution workflow, evidence setting, scoring rule, label projection, and budget caps fixed. Single uses GPT-5 as its sole decomposer; Consensus uses GPT-5, Gemini-3-Pro, and Claude-Opus-4.5. Main-paper Table~4 reports the accuracy and evidence-metric results for all four cells and the paired contrasts $\Delta_{\mathrm{freeze}}=\mathrm{Frozen}-\mathrm{Mutable}$.

The results show a positive freezing effect within both decomposition conditions, a larger effect under Single, and a larger JVE than accuracy gain on Snopes and LIAR-Plus. Because all downstream settings are matched within each decomposition condition, these contrasts isolate the observed effect of changing the target policy from mutable to frozen.

\section{Formalization and Scoring Details}

Given claim $c$ and optional metadata $m$, the representation layer produces frozen atoms $A=\{a_i\}_{i=1}^{n}$ with weights $W=\{w_i\}_{i=1}^{n}$. Execution attaches evidence $E_i$, trace $T_i$, signed score $v_i$, and certificate $\kappa_i$ to each atom; aggregation yields claim score $s_c$ and benchmark label $y_c$. Each atom is encoded as
\begin{equation}
a_i=(s_i,\pi_i,o_i,t_i,\ell_i,q_i,u_i,z_i),
\end{equation}
where $s_i$, $\pi_i$, and $o_i$ are the subject, relation, and object; $t_i$ and $\ell_i$ specify temporal and spatial scope; and $q_i$, $u_i$, and $z_i$ record other truth-conditional qualifiers, attribution, and atom type. An atom must be atomic, entailed by $c$, self-contained, and scope-preserving. The set $A$ must cover every truth-conditional unit in the original claim.

For consensus cluster $G_i$, the representation weight is
\begin{equation}
w_i=\alpha+(1-\alpha)\frac{\sum_{m\in G_i}r_m}{\sum_{m=1}^{M}r_m},
\end{equation}
where $r_m$ is expert $m$'s mean pass rate on atomicity, entailment, self-containment, scope preservation, and claim-level coverage in a training-partition audit. We fix $\alpha=.15$ before end-to-end evaluation. The weight measures confidence in faithful representation, not confidence that the atom is factually true.

For each candidate evidence record $e$, let $a_e$, $d_e$, and $t_e$ denote source authority, primary-source directness, and temporal validity, respectively. All three are normalized to $[0,1]$. Let $\mathcal{K}_i$ contain a mandatory proposition-alignment field, covering the atom's subject, relation, and object, together with every applicable temporal, spatial, quantitative, polarity, modality, comparison, and attribution field. Thus, $\mathcal{K}_i$ is nonempty even when the claim has no optional qualifier. Let $h_{e,k}\in[0,1]$ be the alignment of record $e$ with required field $k$. The record-level minimum alignment and evidence weight are
\begin{equation}
q_e=\min_{k\in\mathcal{K}_i}h_{e,k},
\qquad
\omega_e=\frac{a_e+d_e+t_e+q_e}{4}.
\end{equation}
Only fully aligned records with $q_e=1$ are admitted to $E_i$ and enter scoring; records with $q_e<1$ remain in the trace as misaligned. This hard admission rule enforces the bottleneck principle, so evidence quality cannot compensate for a missing required qualifier.
Pages from the same publisher or derived from the same upstream report are assigned to one source family. Records within a source family are collapsed before scoring by retaining the record with the largest $\omega_ep_e$; hence, $E_i$ contains at most one representative per source family. With evidence stance $\sigma_e\in[-1,1]$, judgment confidence $p_e\in[0,1]$, and the fixed numerical stabilizer $\delta=10^{-8}$, the signed atom score is
\begin{equation}
v_i=\frac{\sum_{e\in E_i}\omega_ep_e\sigma_e}
{\sum_{e\in E_i}\omega_ep_e+\delta}.
\end{equation}

We define the normalized independent-source evidence mass as
\begin{equation}
\mu_i=\min\!\left(1,\frac{1}{2}\sum_{e\in E_i}\omega_ep_e\right).
\end{equation}
The factor $1/2$ scales $\mu_i$ so that two maximum-weight independent source families yield unit mass; the discrete two-source requirement is enforced separately by the certificate rule below. Hard admission makes minimum required-field coverage equal to one whenever $E_i$ is nonempty and zero otherwise. Because $\mu_i$ is also zero when $E_i$ is empty, the minimum of coverage and evidence mass reduces exactly to $\gamma_i=\mu_i$ for a stance-resolved or unverifiable atom.
For a conflict-bearing certificate, we additionally compute the normalized supporting and refuting masses
\begin{equation}
\begin{aligned}
\mu_i^{+}&=\min\!\left(1,\sum_{e\in E_i:\sigma_e>0}\omega_ep_e|\sigma_e|\right),\\
\mu_i^{-}&=\min\!\left(1,\sum_{e\in E_i:\sigma_e<0}\omega_ep_e|\sigma_e|\right).
\end{aligned}
\end{equation}
and set $\gamma_i=\min(\mu_i,\mu_i^{+},\mu_i^{-})$. Empty sums are defined as zero.

Because admission already enforces $q_e=1$, certificate assignment uses the frozen thresholds $p_e\geq.5$ and $|\sigma_e|\geq.5$ for a credible evidence record. Because $E_i$ contains at most one record per source family, distinct qualifying records represent independent source families. A certificate is \emph{stance-resolved} when at least two qualifying records have the same stance sign and none has the opposite sign. It is \emph{conflict-bearing} when at least one qualifying record supports and at least one refutes the atom; because all such records are fully aligned to the frozen fields, the remaining disagreement is treated as irreconcilable at certificate time. Otherwise, the atom is \textsc{Unverifiable}. Let $g_i=1$ for a stance-resolved or conflict-bearing certificate and $g_i=0$ for \textsc{Unverifiable}. With the fixed unresolved penalty $\beta=.5$,
\begin{equation}
z_c=\frac{\sum_i w_i[g_i\gamma_i v_i-(1-g_i)\beta\gamma_i]}
{\sum_i w_i+\delta},
\qquad s_c=50(1+z_c).
\end{equation}
All component scales, $\delta$, $\beta$, and the evidence-mass normalizers were fixed before end-to-end evaluation and shared by all matched variants.

\section{Guarded Execution Details}

Each frozen atom has a persistent execution state containing the atom, source policy, issued queries, retrieved evidence, judgments, provenance, conflicts, certificate status, action history, and remaining budget. Given budget vector $B_i=(b_i^{\mathrm{round}},b_i^{\mathrm{call}},b_i^{\mathrm{search}},b_i^{\mathrm{evidence}})$, deterministic guards remove actions that violate the atom, source policy, schema, or budget. We write an agent-call/search-call cap as $A/S$; the selected $32/16$ setting therefore permits at most 32 agent calls and 16 search calls per atom, in addition to six rounds and 24 retained evidence items. Parallel calls count separately. The router chooses among the remaining actions using certificate completion, missing-qualifier coverage, evidence novelty, and unresolved conflict as ordered criteria; ties prefer the lower-call action.

At each round, the selected operator launches its workers and joins parallel branches at an explicit barrier. Outputs are schema-validated, deduplicated, merged, and checkpointed. Invalid outputs receive bounded retries or deterministic fallback within the same admissible set. Credible, aligned support and refutation that remain irreconcilable form an informative conflict-bearing terminal certificate. Low novelty, source exhaustion, or budget exhaustion instead ends the trace as \textsc{Unverifiable}. Recovery reloads the latest validated checkpoint and cannot modify the atom.

\section{Frozen Label Projection}

Score-to-label mappings are selected on training-partition calibration subsets and frozen before end-to-end evaluation. Snopes and LIAR-Plus use monotone score intervals. Because $\delta>0$, the scoring rule yields $0<s_c<100$, so all intervals can be written as half-open intervals. AVeriTeC uses the following ordered \emph{Full} projection: (1) if any required atom has $g_i=0$, output \textsc{Not Enough Evidence}; (2) otherwise, if any required atom has a conflict-bearing certificate, output \textsc{Conflict/Cherrypicking}; (3) otherwise, output \textsc{Supported} when $s_c\geq50$ and \textsc{Refuted} when $s_c<50$. The boundary at 50 and this rule priority were fixed on the training-partition calibration subset. The \emph{Certificate-aware} calibration baseline applies rules (1) and (3) but omits the explicit conflict-bearing projection in rule (2); conflict-bearing cases are therefore thresholded by $s_c$ in that baseline.

\section{Workflow Operator Examples}

Table~\ref{tab:operator_cases} gives concrete mini-cases for the six operators. Operators are selected per atom and may repeat or compose.

\clearpage
\noindent\begin{minipage}{\columnwidth}
\centering
\scriptsize
\setlength{\tabcolsep}{3pt}
\renewcommand{\arraystretch}{1.1}
\begin{tabularx}{\columnwidth}{@{}>{\bfseries}p{.23\columnwidth}Y@{}}
\toprule
Dataset & Frozen mapping\\
\midrule
Snopes & False: $[0,27)$; Mostly False: $[27,43)$; Mixture: $[43,58)$; Mostly True: $[58,74)$; True: $[74,100)$\\
LIAR-Plus & Pants on Fire: $[0,15)$; False: $[15,32)$; Barely True: $[32,49)$; Half True: $[49,66)$; Mostly True: $[66,83)$; True: $[83,100)$\\
AVeriTeC & If any required atom is unverifiable, output Not Enough Evidence; else, if any required atom is conflict-bearing, output Conflict/Cherrypicking; else, output Supported for $s_c\geq50$ and Refuted for $s_c<50$.\\
\bottomrule
\end{tabularx}
\captionof{table}{Frozen score-to-label mapping after calibration.}
\label{tab:thresholds}
\end{minipage}\par\medskip

\noindent\begin{minipage}{\columnwidth}
\centering
\small
\setlength{\tabcolsep}{3.2pt}
\renewcommand{\arraystretch}{1.06}
\begin{tabularx}{\columnwidth}{@{}>{\raggedright\arraybackslash}p{.19\columnwidth}Ycc@{}}
\toprule
\textbf{Dataset} & \textbf{Mapping} & \textbf{ACC} & \textbf{Macro-F1} \\
\midrule
Snopes & Direct categorical & 36.82 & 31.46 \\
 & Equal-width bins & 34.92 & 29.84 \\
& \textbf{Accuracy-optimized} & \textbf{42.17} & \textbf{37.43} \\
\midrule
LIAR-Plus & Direct categorical & 33.91 & 29.08 \\
 & Equal-width bins & 33.42 & 28.86 \\
& \textbf{Accuracy-optimized} & \textbf{38.41} & \textbf{34.12} \\
\midrule
AVeriTeC & Direct categorical & 57.92 & 49.88 \\
 & Equal-width bins & 54.31 & 45.72 \\
 & Certificate-aware (no conflict projection) & 61.74 & 55.90 \\
& \textbf{Full ordered projection} & \textbf{68.32} & \textbf{62.47} \\
\bottomrule
\end{tabularx}
\captionof{table}{Training-partition calibration of the frozen score-to-label mapping (\%). Bold entries identify the mappings selected before end-to-end evaluation and shared by all workflow variants.}
\label{tab:calibration}
\end{minipage}\par\medskip

\newpage
\section{Metrics and Statistical Protocol}

We report accuracy and macro-F1 on all datasets, Joint Verdict--Evidence (JVE) on Snopes and LIAR-Plus, and the official AVeriTeC Score. For dataset $D$,
\begin{equation}
\mathrm{JVE}_{D}=\frac{100}{|D|}\sum_{c\in D}
\begin{aligned}[t]
&\mathbf{1}[\nu(\hat y_c)=\nu(y_c)]\\[-2pt]
&{}\cdot\mathbf{1}[\mathrm{HM}(\hat E_c,E_c^*)>0.25],
\end{aligned}
\end{equation}
where $\nu$ maps dataset labels to support, refute, mixed, or unverifiable, and $\mathrm{HM}$ is the maximum one-to-one Hungarian token-matching score, normalized by the larger evidence set. The factor 100 reports a percentage; both indicators must equal one. Across three aligned runs, we compute seed summaries, paired bootstrap intervals, and McNemar's test for accuracy.

\section{Workflow Diagnostics}

Operator-selection rates summarize realized traces rather than a prescribed sequence. Classify-and-Act was observed in every atom-level workflow in these runs, while the other operators varied across datasets: Snopes invoked Fan-out-and-Synthesize and Loop-Until-Done most often, LIAR-Plus had the highest Adversarial Verification rate, and AVeriTeC led on Generate-and-Filter and Tournament. No dataset led on every conditional operator, which is consistent with routing that adapts to the claim mix and the evolving certificate state rather than applying one fixed operator ordering.

Terminal states expose work that final accuracy hides. Low novelty stops 18\%, 16\%, and 20\% of atom workflows on Snopes, LIAR-Plus, and AVeriTeC; budget exhaustion accounts for 11\%, 8\%, and 12\%. These outcomes remain explicit instead of being converted into weaker targets. Figures~\ref{fig:operator-selection} and~\ref{fig:termination} show which evidence procedures are composed and why execution stops.

\twocolumn[{\begin{center}
\centering
\small
\setlength{\tabcolsep}{5pt}
\renewcommand{\arraystretch}{1.12}
\begin{tabularx}{\textwidth}{@{}>{\raggedright\arraybackslash}p{.20\textwidth}>{\raggedright\arraybackslash}p{.43\textwidth}Y@{}}
\toprule
\textbf{Operator} & \textbf{Trigger and execution} & \textbf{Persisted artifact}\\
\midrule
Classify-and-Act & Route a temporal wage comparison to legal tables, CPI series, and calculation tools & Atom type, source families, calculation flag\\
Fan-out-and-Synthesize & Search independent agencies and dated archives for a disaster-casualty atom & Source independence and merged support\\
Generate-and-Filter & Diversify fiscal-claim queries; remove verdict pages and wire copies & Retained queries, rejection reasons, novelty\\
Adversarial Verification & Audit transcript speaker, date, quotation boundary, and paraphrase scope & Certificate decision and alignment failures\\
Tournament & Compare support and refutation on citation, time window, denominator, and counterevidence & Winning stance, retained counterevidence, conflict flag\\
Loop-Until-Done & Switch source families after low novelty until certificate, exhaustion, or budget & Stop reason and residual retrieval intents\\
\bottomrule
\end{tabularx}
\captionof{table}{Concrete triggers and persisted artifacts for dynamic workflow operators.}
\label{tab:operator_cases}
\end{center}
}]
\noindent\begin{minipage}{\columnwidth}
\centering
\includegraphics[width=1.0\columnwidth]{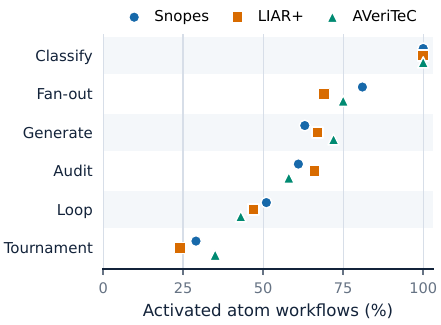}
\captionof{figure}{Operator-selection rates across datasets. Classify-and-Act is invoked for all workflows (100\%); the ordering of conditional operators varies across datasets.}
\label{fig:operator-selection}
\end{minipage}

\newpage
\noindent\begin{minipage}{\columnwidth}
\centering
\includegraphics[width=.72\columnwidth]{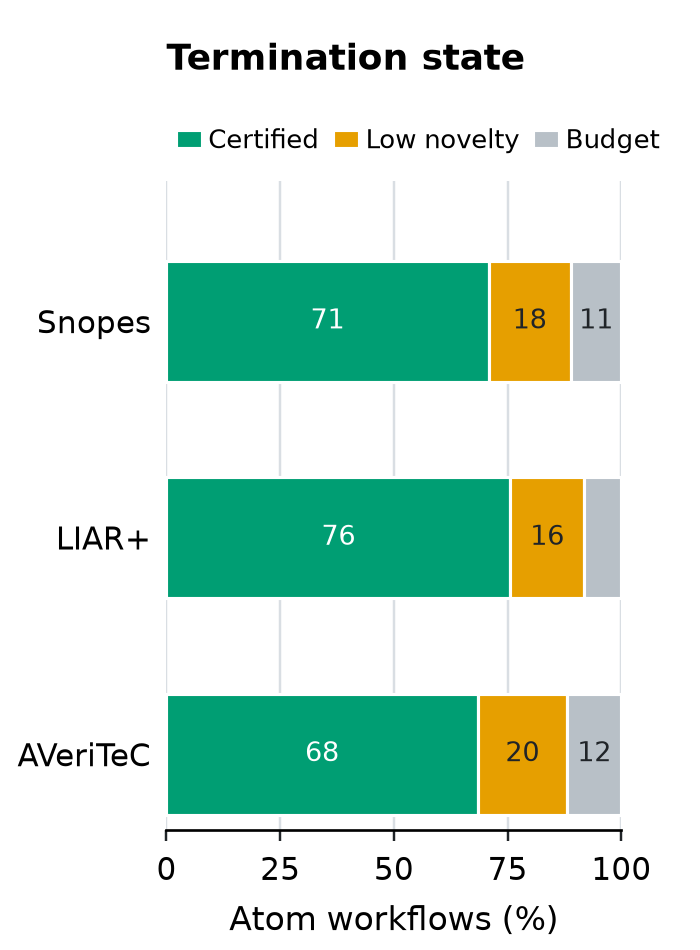}
\captionof{figure}{Terminal states of atom-level workflows. Informative certificates account for 71\%, 76\%, and 68\% of workflows on Snopes, LIAR-Plus, and AVeriTeC.}
\label{fig:termination}
\end{minipage}

\end{document}